\documentclass{article}
\usepackage{microtype}
\usepackage{graphicx}
\usepackage{booktabs}
\usepackage{array}
\newcolumntype{P}[1]{>{\raggedright\arraybackslash}p{#1}}
\usepackage{multirow}
\usepackage{xcolor}
\usepackage{hyperref}

\usepackage[preprint]{icml2026}
\usepackage{amsmath,amssymb,mathtools}
\usepackage[capitalize,noabbrev]{cleveref}
\usepackage{xspace}

\graphicspath{{figs/}}
\newcommand{\ours}{EGM\xspace}

\icmltitlerunning{Evidence-Gated Memory for Self-Improving Multimodal Agents}

\begin{document}

\twocolumn[
  \icmltitle{Lucky Runs or Real Lessons? Evidence-Gated Memory\\for Self-Improving Multimodal Agents}
  \begin{icmlauthorlist}
    \icmlauthor{Munan Ning}{pkusz,pcl}
    \icmlauthor{Hao Li}{pkusz}
    \icmlauthor{Li Yuan}{pkusz,pcl}
  \end{icmlauthorlist}
  \icmlaffiliation{pkusz}{Peking University Shenzhen Graduate School, Shenzhen, China}
  \icmlaffiliation{pcl}{Peng Cheng Laboratory, Shenzhen, China}
  \icmlcorrespondingauthor{Li Yuan}{yuanli-ece@pku.edu.cn}
  \icmlkeywords{multimodal agents, automated agent design, self-improvement, agent memory}
  \vskip 0.08in
  {\centering\small $^1$Peking University Shenzhen Graduate School, Shenzhen, China\quad $^2$Peng Cheng Laboratory, Shenzhen, China\par}
  \vskip 3pt
  {\centering\small Correspondence to: Li Yuan \textless\href{mailto:yuanli-ece@pku.edu.cn}{yuanli-ece@pku.edu.cn}\textgreater\par}
  \vskip 0.2in
]
\makeatletter
\global\icml@noticeprintedtrue
{\let\thefootnote\relax\footnotetext{\hspace*{-\footnotesep}\textit{Preprint.}}}
\makeatother

\begin{abstract}
Self-improving agents usually rely on validation scores to decide which changes to keep. The same agent, however, can score very differently across repeated runs. In three runs of one ReAct agent on the same 100 questions, accuracy spans 7.7 percentage points, which makes it difficult to tell real improvements from favorable random variation. We study how this uncertainty affects learning from experience in multimodal agents. We decompose learning from experience into execution, attribution, summarization, and selection, and examine how each stage contributes to improvement. Based on this framework, we introduce evidence-gated memory (\ours), a simple method that uses labelled execution traces to diagnose failures and evaluates targeted changes repeatedly before adding them to the agent. Across two multimodal tool-use benchmarks and two backbone models, \ours improves test accuracy by 4.8 to 10.0 percentage points over the initial ReAct agent and by 5.7 to 9.4 points over ADAS-MM, a score-driven meta agent search. All 12 \ours searches improve on ReAct, compared with 4 of 12 for ADAS-MM. Ablations with DeepSeek show that failure diagnosis and repeated evaluation contribute more to these gains than the organization of the search history. Evaluating each change only once increases validation accuracy but reduces test accuracy by up to 4.2 points. These results show that the evidence behind a proposed improvement matters, and they raise the further question of how individual lessons shape an agent's decisions and its later performance.
\end{abstract}

\section{Introduction}
\label{sec:intro}

\begin{figure*}[t]
\centering
\includegraphics[width=\textwidth]{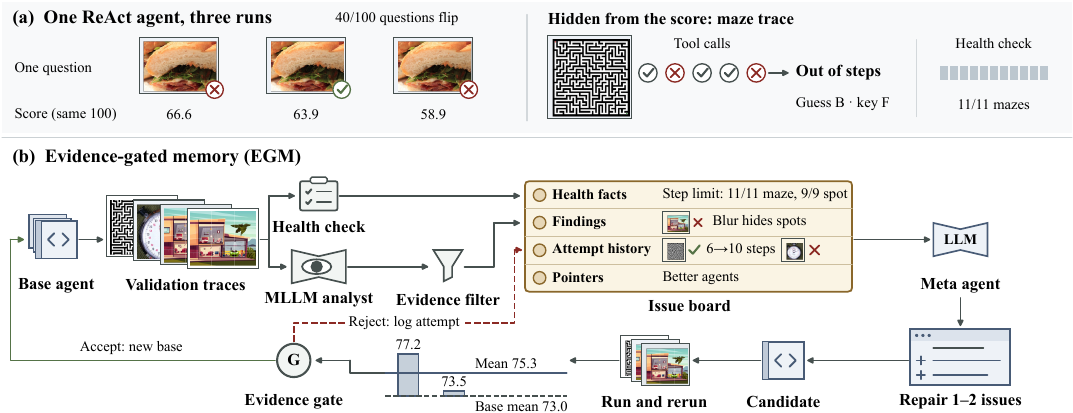}
\caption{Overview. (a)~One ReAct agent, run three times on the same 100 TIR-Bench validation questions, scores 66.6, 63.9, and 58.9. Forty questions change score across the runs, and the score does not reveal that the agent runs out of steps on all 11 maze questions. (b)~\ours. A health check and an MLLM analyst turn the base agent's traces and images into an issue board, and the meta agent repairs one or two of the issues. A candidate that passes the gate is evaluated again and replaces the base only if the mean of both runs still passes.}
\label{fig:overview}
\end{figure*}

An agent that improves itself has to learn from its own runs. Meta agent search~\citep{hu2025adas,zhang2025aflow} does this for multimodal large language model (MLLM) agents. A meta agent writes the code of a task agent, scores it on a validation set, and stores it in an archive, from which the next agent is written. Because the designer improves the system that solves the task, the loop is a practical form of recursive self-improvement~\citep{schmidhuber2003godel,zhang2026dgm}.

In this loop the validation score is the only feedback, and for multimodal tool use it is an unreliable one (\cref{fig:overview}a). We study tool-based visual reasoning~\citep{tirbench} and instrument reading~\citep{lin2025measurebench}. Three runs of the same ReAct agent on the same 100 TIR-Bench validation questions score 66.6\%, 63.9\%, and 58.9\%, and 40 questions change score between runs. On MeasureBench, score-driven searches select agents that beat ReAct on validation but fall below it on test. Such variation makes \emph{selection}, the decision of which change to keep, unreliable. Aggregate scores also say little about why a run failed. Our ReAct agent ran out of steps on all 11 maze questions, a recurring failure that was visible only in the execution traces. This kind of information is what \emph{attribution}, the step that explains failures, depends on.

Work on self-improving agents has developed many ways to organize, abstract, store, and retrieve experience, but it has paid less attention to the evidence needed to decide whether a lesson should be kept. \Cref{sec:framework} formalizes this question. We define the value of a change as its expected gain on the task distribution and decompose learning from experience into execution, attribution, summarization, and selection. Recent refinements of meta agent search mainly change summarization, that is, which part of the archive the meta agent sees, and they select the agent with the best single validation score. Evidence-gated memory (\ours, \cref{fig:overview}b) keeps summarization simple and concentrates on attribution and selection. An MLLM analyst diagnoses failures from labelled traces, the meta agent makes a targeted change, and a gate keeps the change only if it passes on its first evaluation and again on the mean of two evaluations. The gate uses three hand-set integer thresholds, and we intend it as a simple probe of the problem. Passing it provides repeated validation evidence for a change. Whether the lesson behind the change is correct remains open, and we return to this question in \cref{sec:conclusion}.

Our contributions are as follows.
\begin{itemize}
\item \textbf{A framework for learning from experience.} We define the value of a change and decompose learning from experience into four stages. ADAS, Top-$k$, KDLoop-lite, and \ours are instances of this loop that differ in which stages they invest in (\cref{sec:framework}).
\item \textbf{A comparison of the stages.} In ablations with DeepSeek, removing the analyst or the second evaluation lowers test accuracy more than removing the search history. Curated archives and lesson memories do not clearly improve on the plain archive of ADAS. Evaluating each change only once raises validation accuracy and lowers test accuracy.
\item \textbf{A simple method with large and consistent gains.} \ours uses three hand-set thresholds and one re-evaluation. On both benchmarks with both backbones, it improves test accuracy by 4.8 to 10.0 points over its initial ReAct agent and by 5.7 to 9.4 points over ADAS-MM. All 12 of its searches improve on ReAct, compared with 4 of 12 for ADAS-MM.
\end{itemize}

\section{Learning from Experience, Formally}
\label{sec:framework}

\textbf{Setting.} Each task agent is Python code, a function \texttt{forward(task,\,images)} built from a small API of model calls that accept images and a ReAct loop~\citep{yao2023react} whose tools crop image regions and run sandboxed Python~\citep{zhao2025pyvision}. Each question has an output budget of $B$ tokens, including reasoning. The meta agent writes agents in this API with the prompt and debugging loop of ADAS. A search evaluates candidates on the validation set within a budget of $N$ evaluations.

\subsection{Learning objective}
\label{sec:objective}

Let $\mathcal D$ be the task distribution and $R(H,q,\omega)\in[0,1]$ the score of agent $H$ on question $q$ under run randomness $\omega$ (token sampling, tool latency, timeouts). The value of an agent, and the value of a change $m$ to it, are
\begin{equation}
\begin{aligned}
V(H)&=\mathbb E_{q\sim\mathcal D,\,\omega}\bigl[R(H,q,\omega)\bigr],\\
\Delta_H(m)&=V(H\oplus m)-V(H).
\end{aligned}
\label{eq:value}
\end{equation}
We call $m$ a \emph{beneficial change} when $\Delta_H(m)>0$. The learner never observes $\Delta_H(m)$. It estimates it from a finite validation set and a few runs,
\begin{equation}
\widehat\Delta^{(r)}_H(m)=\Delta_H(m)+b_{\mathrm{val}}(m)+\varepsilon^{(r)}_m,
\label{eq:estimate}
\end{equation}
where $r$ indexes evaluation runs, $\varepsilon^{(r)}_m$ is run randomness, and $b_{\mathrm{val}}(m)$ is the gap between the gain on the fixed validation questions and the gain on $\mathcal D$, shared by every run on those questions. Averaging $K$ runs shrinks $\varepsilon$ by $1/\sqrt K$ but leaves $b_{\mathrm{val}}$. On MeasureBench, for example, the validation set has 25 questions per reading type, while 664 of the 1,080 test questions (61.5\%) are dial readings. We call a candidate a \emph{lucky run} when its estimate is positive only because of these error terms, that is, when $\widehat\Delta^{(r)}_H(m)>0$ although $\Delta_H(m)\le 0$. A positive $\Delta_H(m)$ measures the \emph{utility} of the change on $\mathcal D$. It does not show that the lesson behind the change is correct, or that the change would help on another task distribution.

\subsection{A four-stage learning loop}
\label{sec:loop}

One round $t$ of learning maps the current agent $H_t$ to $H_{t+1}$ in four stages:
\begin{equation}
\begin{aligned}
\mathcal Z_t &\sim P(\cdot\mid H_t,\mathcal Q_{\mathrm{val}}) && \text{execution}\\
E_t &= A\bigl(O_\kappa(\mathcal Z_t)\bigr) && \text{attribution}\\
m_t &\sim S(\cdot\mid E_t,M_t,H_t) && \text{summarization}\\
H_{t+1} &= \Pi(H_t,m_t,Y_t) && \text{selection}
\end{aligned}
\label{eq:loop}
\end{equation}
\textbf{Execution} runs the agent on the validation questions $\mathcal Q_{\mathrm{val}}$. Each run is one draw of $\omega$, so every later stage inherits this noise.
\textbf{Attribution} explains the runs. The view $O_\kappa$ fixes what the learner sees, from one accuracy per agent to the full trace with images and the correct answer, and $A$ credits outcomes to causes. Information that $O_\kappa$ discards cannot be recovered by later stages. An accuracy, for example, does not reveal that the agent ran out of steps on every maze question.
\textbf{Summarization} turns the explanations $E_t$ and the memory $M_t$ into a change. Here $S$ is the meta agent, and $M_t$ is the memory it is shown, such as a scored archive, its best $k$ agents, a list of lessons, or an issue board. The change $m_t$ is either a new agent or an edit of $H_t$. Most prior work innovates in this stage.
\textbf{Selection} decides from evaluation evidence $Y_t$, the scores of $H_t\oplus m_t$ on $\mathcal Q_{\mathrm{val}}$ together with the recorded scores of $H_t$, whether $H_{t+1}=H_t\oplus m_t$ or $H_{t+1}=H_t$. Score-driven searches keep an archive of scored agents rather than one agent. For them, $H_t$ denotes the archive member with the best score, the agent the search would return, and selection adds every $H_t\oplus m_t$ to the archive. In all cases, $V$ is applied to a single agent.

\subsection{Where improvement is lost}
\label{sec:lost}

A round gains $\Delta_{H_t}(m_t)$ if selection accepts $m_t$ and nothing otherwise. Two stages can lose this gain. Summarization may propose no change with positive value, and most prior work tries to improve this stage. Selection may accept a change with $\Delta\le 0$ or reject one with $\Delta>0$. These errors compound. A rejected change costs one evaluation, whereas an accepted change becomes part of $H_{t+1}$, and every later round builds on it. Score-driven search makes these errors systematic. It keeps every candidate and returns the one with the highest estimate. Among many candidates, the highest estimate tends to carry a large positive error, so the selected agent's validation score overstates its value~\citep{blum2015ladder,dwork2015reusable}. \Cref{sec:exp} measures this gap.

\Cref{tab:instances} places four methods in the loop. The three score-driven searches share one selection rule and differ mainly in summarization. \ours keeps summarization simple and invests in attribution and selection instead.

\begin{table*}[t]
\caption{Methods as instances of the four-stage loop. All execute candidate agents on the same validation set.}
\label{tab:instances}
\centering
\footnotesize
\setlength{\tabcolsep}{5pt}
\begin{tabular}{@{}l P{4.1cm} P{4.1cm} P{4.1cm}@{}}
\toprule
Method & Attribution $A\circ O_\kappa$ & Summarization $S$ & Selection $\Pi$ \\
\midrule
ADAS-MM & none beyond the score & full scored archive $\to$ new agent & keep all; return best single score \\
Top-$k$ & none beyond the score & best 4 agents $\to$ new agent & same \\
KDLoop-lite & one LLM lesson per candidate, from its code and score & best 7 agents and lessons $\to$ new agent & same \\
\ours & health check and MLLM analyst on labelled traces with images & issue board $\to$ targeted repair of the base & gate $G$ on first run and two-run mean \\
\bottomrule
\end{tabular}
\end{table*}

\section{Evidence-Gated Memory}
\label{sec:method}

\subsection{Overview and design principles}
\label{sec:principles}

\ours keeps one base agent $b$, initially ReAct, together with all of its validation evaluations, and runs the loop of \cref{eq:loop} (\cref{fig:overview}b). Its design follows three principles. First, failures are diagnosed from evidence. A score cannot explain a failure, so the learner reads the runs themselves, and every diagnosis must cite questions that the agent actually failed. Second, changes are targeted. Each change edits the current base to fix named issues, so its expected improvement is tied to known task families. Third, acceptance requires repeated evidence. One validation score is a noisy draw, so a change that passes once is evaluated again and becomes part of the agent only if the mean of both runs still passes.

\ours keeps two kinds of memory. The explicit memory consists of the issue board, the attempt history, and pointers to archived agents. It is shown to the meta agent and records every attempt, whether accepted or not. The implicit memory is the code of the base agent, into which accepted changes are written and which shapes all later behavior. The gate controls only this second kind.

\subsection{Evidence-grounded attribution}
\label{sec:attribution}

Whenever the base changes, \ours diagnoses it again, per task family, from two sources. A \emph{health check} counts failure modes that need no model call, such as empty answers or loops that ran out of steps. An MLLM \emph{analyst} reads the family's validation questions with their images, correct answers, and the base's traces, and returns findings that name a cause, the questions it explains, and a change. A program drops every cited question that the base answered correctly, so each finding rests on observed failures (\cref{app:impl} lists the fields).

\subsection{Targeted repair}
\label{sec:repair}

The health check and the findings form an \emph{issue board}, organized by task family. Next to it, the meta agent sees the \emph{attempt history} of earlier candidates and \emph{pointers} to archived agents that do better on a family than the base. It picks one or two issues as \emph{targets}, edits the base to repair them, and returns their families $T$.

\subsection{Evidence-gated selection}
\label{sec:gate}

Let $a_f(x)$ be the summed score of agent $x$ on the questions of family $f$ in one evaluation, and $\bar a_f(b)$ the base's mean over its evaluations (three for the initial ReAct). A candidate $c$ gains, in questions, on its target families and on the others
\begin{equation}
\begin{aligned}
\Delta_T&=\textstyle\sum_{f\in T}\bigl(a_f(c)-\bar a_f(b)\bigr),\\
\Delta_O&=\textstyle\sum_{f\notin T}\bigl(a_f(c)-\bar a_f(b)\bigr).
\end{aligned}
\end{equation}
The gate admits two kinds of change, a change that fixes its targets at a bounded cost on the other families and a change with sufficient overall gain,
\begin{equation}
\begin{aligned}
G(\Delta_T,\Delta_O)=\mathbf 1\bigl[&(\Delta_T\ge\tau_T\wedge\Delta_O\ge-\lambda)\\
&\vee\;(\Delta_T+\Delta_O\ge\tau_G)\bigr],
\end{aligned}
\label{eq:accept}
\end{equation}
where $\tau_T$ is the minimum target gain, $\lambda$ the tolerated loss on other families, and $\tau_G$ the minimum total gain. Only a candidate that passes once is evaluated again with fresh samples, and it replaces the base only if the gate also holds for the mean of the two runs:
\begin{equation}
\operatorname{Accept}(c)=G\bigl(\Delta^{(1)}\bigr)\cdot G\Bigl(\tfrac12\bigl(\Delta^{(1)}+\Delta^{(2)}\bigr)\Bigr),
\label{eq:twostage}
\end{equation}
with $\Delta^{(r)}=(\Delta_T,\Delta_O)$ from run $r$. Both runs count toward $N$. The search returns the last accepted base instead of the candidate with the highest single score.

\textbf{Thresholds.} We set $\tau_T=1$, $\lambda=2$, and $\tau_G=2$ by hand on early TIR-Bench validation runs and use them unchanged in every setting. \Cref{sec:conclusion} discusses their limitations.

\section{Experiments}
\label{sec:exp}

\textbf{Benchmarks.} TIR-Bench~\citep{tirbench} tests visual reasoning with tools. We use 12 of its 13 tasks, with 100 validation questions stratified by task and 883 test questions. MeasureBench~\citep{lin2025measurebench} asks for instrument readings. We use its real photographs, with 100 validation questions (25 per reading type) and 1,080 test questions, and score answers with its official interval scorer. All searches, including the analyst, see only validation data. Each selected agent is evaluated once on the test set after all searches have finished.

\textbf{Implementation.} The meta agent, task agents, and analyst all use \texttt{deepseek-v4.1-flash}~\citep{deepseekv4}. We repeat the main comparison with \texttt{qwen3.8-flash} in all three roles. All methods share $B=49{,}152$ tokens, the hand-designed initial agents, and $N=10$ evaluations, with three seeds per method. Test questions on which a Python call hit the 30-second limit under machine load are re-run once, with the same rule for every agent. Three task-independent rules constrain the repairs of \ours (\cref{app:impl}). They were derived from failures in early TIR-Bench validation runs, so the results on MeasureBench and with the second backbone test whether they transfer.

\textbf{Baselines.} The hand-designed agents are the ADAS seeds adapted to images, including Direct and CoT~\citep{wei2022cot}, and a ReAct agent with cropping and Python (six steps). ReAct-12 doubles the steps and falls back to a direct answer. ADAS-MM ports ADAS to our framework. Its meta agent sees the full scored archive and is asked for an interestingly new agent, and the agent with the best single validation score is returned. Top-$k$ shows the meta agent only the four best agents~\citep{el2025inefficiencies}, and KDLoop-lite adds a lesson memory in the style of KDLoop~\citep{zhou2026embodied}.

\subsection{Does the search reliably improve the agent?}
\label{sec:main}

\begin{table}[t]
\caption{Accuracy (\%). Searched methods use 10 validation evaluations and report the mean $\pm$ std over three seeds. Valid is the validation accuracy of the selected agent (for \ours, the mean of its evaluations).}
\label{tab:main}
\centering
\footnotesize
\setlength{\tabcolsep}{2.6pt}
\begin{tabular}{lcccc}
\toprule
 & \multicolumn{2}{c}{TIR-Bench} & \multicolumn{2}{c}{MeasureBench} \\
\cmidrule(lr){2-3}\cmidrule(lr){4-5}
Method & Valid & Test & Valid & Test \\
\midrule
\multicolumn{5}{l}{\emph{DeepSeek-V4.1-Flash}} \\
Direct              & 49.7 & 46.6 & 32.0 & 29.6 \\
CoT & 43.6 & 44.7 & 31.0 & 28.4 \\
ReAct & 63.1 & 66.9 & 42.7 & 42.8 \\
ReAct-12 & -- & 70.9 & -- & 45.1 \\
ADAS-MM & 71.2 & 71.1{\scriptsize$\pm$1.8} & 45.3 & 40.8{\scriptsize$\pm$1.9} \\
Top-$k$ & 70.9 & 69.1{\scriptsize$\pm$0.9} & 47.0 & 41.0{\scriptsize$\pm$0.4} \\
KDLoop-lite & 68.2 & 68.0{\scriptsize$\pm$2.1} & 49.0 & 41.4{\scriptsize$\pm$1.6} \\
\textbf{\ours (ours)} & 75.4 & \textbf{76.9}{\scriptsize$\pm$0.5} & 55.7 & \textbf{49.2}{\scriptsize$\pm$2.8} \\
\midrule
\multicolumn{5}{l}{\emph{Qwen3.8-Flash} (test only)} \\
ReAct               &  & 69.0 &  & 42.0 \\
ADAS-MM             &  & 65.4{\scriptsize$\pm$1.5} &  & 39.5{\scriptsize$\pm$3.0} \\
\textbf{\ours (ours)} &  & \textbf{74.9}{\scriptsize$\pm$3.0} &  & \textbf{46.8}{\scriptsize$\pm$2.7} \\
\bottomrule
\end{tabular}
\end{table}

\begin{figure}[!t]
\centering
\includegraphics[width=\columnwidth]{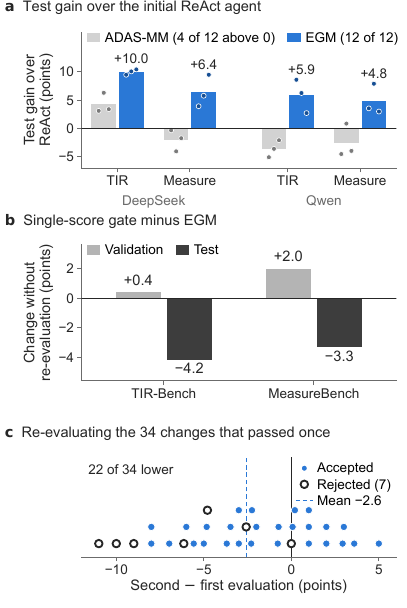}
\caption{Test gains of \ours and the effect of re-evaluation. (a)~Test accuracy gain of the agents selected by ADAS-MM and \ours over the initial ReAct agent on TIR-Bench (TIR) and MeasureBench (Measure). Bars show the mean of three searches, and dots show individual searches. (b)~Accuracy of the agents selected with the single-score gate minus that of \ours, with DeepSeek and three searches each. (c)~Difference between the second and the first validation accuracy, with the same code on the same questions, for the 34 candidates that passed the gate on their first evaluation in the 12 searches of \ours. Each dot is one candidate, and dots with equal values are stacked. A candidate is kept only if the gate also holds for the mean of both runs (\cref{eq:twostage}).}
\label{fig:main}
\end{figure}

\ours achieves the best test accuracy in every setting (\cref{tab:main}, \cref{fig:main}a). It improves on its initial ReAct agent by 4.8 to 10.0 points, 6.8 on average over the four settings, and on ADAS-MM by 5.7 to 9.4 points, 7.7 on average. On TIR-Bench with DeepSeek, it reaches 76.9\%, which is 5.7 points above ADAS-MM and 10.0 points above ReAct. Allowing more steps accounts for part of the gain. ReAct-12 reaches 70.9\% on TIR-Bench and 45.1\% on MeasureBench, and \ours is 5.9 and 4.1 points above it. With Qwen, \ours reaches 74.9\% and 46.8\%, which is 9.4 and 7.3 points above ADAS-MM. ADAS-MM falls below its initial ReAct agent on both benchmarks with this backbone.

All 12 searches of \ours select an agent that beats ReAct on test, compared with 4 of 12 for ADAS-MM (\cref{fig:main}a, \cref{tab:seeds}). In each setting, the worst seed of \ours beats the best seed of ADAS-MM, with 76.4 versus 73.2 on TIR-Bench and 46.8 versus 42.5 on MeasureBench for DeepSeek, and 71.7 versus 66.9 and 45.0 versus 42.9 for Qwen (\cref{app:seeds}). On MeasureBench with DeepSeek, all three score-driven searches select agents that beat ReAct on validation (45.3 to 49.0 versus 42.7) but fall below it on test (40.8 to 41.4 versus 42.8).

\subsection{Which stage matters?}
\label{sec:ablation}

\begin{table}[t]
\caption{Ablations on DeepSeek (three new searches each, mean $\pm$ std). The single-score gate judges a candidate once, against the base's first evaluation.}
\label{tab:ablation}
\centering
\footnotesize
\setlength{\tabcolsep}{2.6pt}
\begin{tabular}{lcccc}
\toprule
 & \multicolumn{2}{c}{TIR-Bench} & \multicolumn{2}{c}{MeasureBench} \\
\cmidrule(lr){2-3}\cmidrule(lr){4-5}
Variant & Valid & Test & Valid & Test \\
\midrule
\ours                    & 75.4 & \textbf{76.9}{\scriptsize$\pm$0.5} & 55.7 & \textbf{49.2}{\scriptsize$\pm$2.8} \\
\quad $-$ analyst        & 71.5 & 72.1{\scriptsize$\pm$0.8} & 46.6 & 43.9{\scriptsize$\pm$4.9} \\
\quad $-$ images         & 72.4 & 74.8{\scriptsize$\pm$0.9} & 52.3 & 47.2{\scriptsize$\pm$1.0} \\
\quad $-$ history, pointers & 73.8 & 74.5{\scriptsize$\pm$1.9} & 52.0 & 47.7{\scriptsize$\pm$1.2} \\
\quad single-score gate  & 75.8 & 72.7{\scriptsize$\pm$1.6} & 57.7 & 45.9{\scriptsize$\pm$1.1} \\
\bottomrule
\end{tabular}
\end{table}

We weaken one stage of \ours at a time, using DeepSeek only (\cref{tab:ablation}). Every ablation lowers mean test accuracy. Weakening attribution (no analyst) or selection (each candidate judged once) costs the most, 3.3 to 5.3 points, whereas removing images or the history costs 1.5 to 2.4 points. On TIR-Bench, all 12 ablation seeds fall below the worst seed of \ours. On MeasureBench, individual seeds overlap.

\textbf{Attribution.} Without the analyst, the issue board contains only the health check, and test accuracy drops by 4.8 points on TIR-Bench and 5.3 points on MeasureBench. Without images, the analyst reads the traces as text only, and accuracy drops by 2.1 and 2.0 points. The citation filter of \cref{sec:attribution} is necessary. Before it was added, only 112 of the 212 questions cited by the analyst had been answered wrongly by the base. Even without the analyst, the gated search, which then relies only on the model-free health check, exceeds all three score-driven searches in mean test accuracy (72.1\% and 43.9\%).

\textbf{Summarization.} Without the attempt history and pointers, accuracy drops by 2.4 and 1.5 points. Across methods, a curated view of the archive (Top-$k$) and LLM-written lessons (KDLoop-lite) score below the full archive of ADAS-MM on TIR-Bench and within 0.6 points of it on MeasureBench (\cref{tab:main}).

\subsection{Better agents or luckier searches?}
\label{sec:luck}

The single-score gate shows that evaluating each change only once can produce apparent progress (\cref{fig:main}b). It applies the thresholds of \ours but judges a candidate once, against the base's first evaluation. Compared with \ours, its searches report higher validation accuracy, by 0.4 and 2.0 points, and select agents with lower test accuracy, by 4.2 and 3.3 points. The search thus overfits its own validation results. The next paragraph shows that part of this overfitting comes from selecting on run randomness, which differs from overfitting to the validation questions in the classical sense.

Re-evaluation shows that a single score tends to overstate the candidate it selects (\cref{fig:main}c). Over the 12 searches of \ours, 34 candidates passed the gate on their first evaluation. When the same code was run again on the same questions, 22 of them (64.7\%) scored lower. Averaged over all 34 candidates, the second score was 2.6 points below the first, with a largest drop of 11.0 points, and 7 candidates (20.6\%) failed the gate on the mean of the two runs. Because code and questions are fixed, $b_{\mathrm{val}}$ in \cref{eq:estimate} cancels, and the drop reflects selection on the run randomness $\varepsilon$. This is the winner's curse described in \cref{sec:lost}. A search that keeps single scores would have built on each of these 7 candidates.

Validation gains also shrink on test. Measured against ReAct on the same split, each of the 24 agents selected by ADAS-MM and \ours gains less on test than on validation. This gap combines the selection effect above with $b_{\mathrm{val}}$, the difference between the 100 validation questions and the test distribution, so it does not measure luck by itself.

A larger search budget does not help ADAS-MM. With as many tokens as \ours (13 and 17 evaluations), it selects the same agents on TIR-Bench, and its test accuracy on MeasureBench drops from 40.8\% to 38.5\%.

\section{Related Work}
\label{sec:related}

\textbf{Automated agent design and self-improvement.} Meta agent search writes agent code and keeps a scored archive~\citep{hu2025adas}. Related systems search operator workflows~\citep{zhang2025aflow}, agent graphs~\citep{zhuge2024gptswarm}, modular design spaces~\citep{shang2025agentsquare}, agentic supernets~\citep{zhang2025maas}, or prompts and topologies of multi-agent systems~\citep{zhou2025mass,yuan2025evoagent}. Prompt optimizers follow the same propose--evaluate--select loop~\citep{yang2024opro,fernando2024promptbreeder,khattab2024dspy,yuksekgonul2025textgrad}, and LLM-guided program search applies it to algorithm discovery~\citep{romera2024funsearch,novikov2025alphaevolve,lange2026shinka}. Self-referential systems let the improver rewrite itself~\citep{zelikman2024stop,yin2025godel,zhang2026dgm}. In our four stages, these methods differ mainly in the design space and in summarization, and most select a candidate by its score in one evaluation.

\textbf{Learning from experience and agent memory.} Agents critique and retry their own outputs~\citep{shinn2023reflexion,madaan2023selfrefine,liu2025teaser,zhu2026omnihuman}, or distill trajectories into insights, workflows, reasoning strategies, and evolving contexts~\citep{zhao2024expel,wang2025awm,suzgun2025cheatsheet,ouyang2025reasoningbank,zhang2026ace,xu2025amem}. \citet{zhang2024memorysurvey} survey such memories. Inside agent search, AFlow records whether each modification succeeded~\citep{zhang2025aflow}, ShinkaEvolve, VTOS, and KDLoop distill insights or typed lessons~\citep{lange2026shinka,ge2026vtos,zhou2026embodied}, VisualEvolve evolves visual skills~\citep{wang2026visualevolve}, and showing only the top designs beats showing the full archive~\citep{el2025inefficiencies}. Harness optimizers read text-agent traces without labels~\citep{harness2,rho2026}. Recent audits report that useful memories degrade when an LLM keeps updating them~\citep{zhang2026faulty} and trace where self-evolving memory systems lose their gains~\citep{fang2026where}. Our ablations are consistent with these reports, as more elaborate summaries brought little gain in our setting.

\textbf{Multimodal tool-using agents.} Visual programs compose vision modules in code~\citep{gupta2023visprog,suris2023vipergpt}, and MLLM agents call tools, sketch, crop, or run Python over images~\citep{yang2023mmreact,hu2024sketchpad,zhao2025pyvision,zhang2025thyme,zheng2025deepeyes}, and \citet{su2025thinkingimages} survey this ``thinking with images'' line. Other agents grow an API on demand from task queries~\citep{vadar2025}, evolve a tool library from solved problems~\citep{tvp2025}, or keep stateful multimodal experiences~\citep{museagent2026}. TIR-Bench~\citep{tirbench} and MeasureBench~\citep{lin2025measurebench} test such agents, and we search over agents in this space.

\textbf{Noise and selection.} Reusing a holdout to select among many candidates overfits it~\citep{blum2015ladder,dwork2015reusable}, and adaptively chosen in-context examples overfit the context~\citep{li2026price}. LLM benchmark scores vary across runs~\citep{madaan2024variance}, which calls for error bars and paired tests~\citep{miller2024errorbars,dror2018hitchhiker} or for coupling the sampling randomness of compared models~\citep{corvelobenz2025coupled}. White-box methods verify a memory locally from the model's log-probabilities~\citep{yin2026anchor}. \ours stays black-box and repeats evaluations only on the base and on candidates that already pass once.

\section{Conclusion and Limitations}
\label{sec:conclusion}

\textbf{Learning from experience.} Across two multimodal benchmarks and two backbone models, \ours improves test accuracy by 4.8 to 10.0 percentage points over the initial ReAct agent and by 5.7 to 9.4 points over ADAS-MM. All 12 \ours searches improve on their initial agent. Our ablations with DeepSeek suggest that diagnosing failures and evaluating proposed changes repeatedly contribute more to these gains than further organizing the search history.

\textbf{The limits of heuristic selection.} Most self-improving systems invest in how experience is organized, stored, and retrieved, and they decide what to keep by a single validation score, which is itself a heuristic. \ours makes this decision with three hand-set thresholds and a single re-evaluation, and it outperforms the score-driven searches we compare against in every setting. That a rule this simple works so well suggests that the decision of which experiences to retain has received less principled treatment than it needs. \ours does not supply that treatment. Its heuristics neither account for the uncertainty of the observed gains nor provide a principled estimate of the value of a proposed change (\cref{app:impl} lists further limits of the thresholds). It also requires labelled validation data, and our experiments cover three search seeds per setting.

\textbf{Does a successful change validate the lesson?} In one TIR-Bench search, the analyst attributed missed visual differences to excessive image blurring, and the revised agent, which removed the blur, passed the gate (\cref{app:family}). Whether the blurring caused the original errors, and under what conditions removing it would help, remain unclear. \ours checks whether a change passes the gate across two validation runs, not whether the lesson behind it is correct. A change can improve performance even when the explanation that motivated it is wrong. Conversely, a useful lesson may correct an intermediate decision, such as where to crop or whether to run Python, without improving the final answer.

\textbf{Towards valuing individual lessons.} Understanding how agents learn from experience requires evidence about which decisions a lesson changes and how those decisions affect subsequent outcomes. White-box access to action or token probabilities offers a way to examine how a lesson influences the agent's choices. Estimating the contribution of those choices to future performance remains an open problem. Developing principled ways to assign value to individual lessons is a central challenge for self-improving agents.

\bibliography{refs}
\bibliographystyle{icml2026}

\newpage
\appendix
\onecolumn

\section{Implementation Details of \ours}
\label{app:impl}

\textbf{Health check.} For each task family, a program reads the base's validation results and reports, without any model call, the number of empty answers, the share of ReAct loops that ran out of steps, the number of model calls cut off at their token limit, the number of Python errors, and the accuracy.

\textbf{Analyst.} One call of the task model per family receives the base's code and every validation question of the family with its image, the correct answer, the agent's answer, and a shortened trace. It returns findings, each with a cause, the identifiers of the questions it explains, and a concrete change to the code. A program then removes every cited question that the base answered correctly or that failed with an API error, and drops findings left without a cited question.

\textbf{Attempt history and pointers.} The attempt history lists every earlier candidate with its targets, the gate's decision, and its health check. A pointer names an archived agent that solves at least two more questions of a family than the base, so the meta agent can reuse its code for that family.

\textbf{Gate thresholds.} The thresholds count questions, so one question weighs the same in small and large families. They were set for a validation set of 100 questions, and the first branch of \cref{eq:accept} admits a candidate that loses one question overall ($\Delta_T=1$, $\Delta_O=-2$).

\textbf{Repair rules.} Three task-independent rules constrain every repair. The ReAct step limit must not shrink, a new model call must fall back to the base's answer when it returns nothing, and repairs are placed inside the ReAct loop.

\section{Results by Task Family and Reading Type}
\label{app:family}

\cref{tab:family,tab:reading} break down the DeepSeek test accuracy of \cref{tab:main}. On TIR-Bench, \ours is best on 7 of 12 task families. Its largest gains over ReAct are on maze (19.0 points) and spot the difference (21.8). On both, the health check reported that ReAct ran out of steps on every validation question, and in all three seeds the first accepted repair raised the step limit. ReAct-12 obtains about half of this gain. The rest coincides with repairs of the analyst's findings, such as removing a heavy blur that erased small differences. \ours also gains 8.2 to 12.8 points on color, instrument, OCR and RefCOCO, where more steps alone (ReAct-12) change ReAct's accuracy by $-3.0$ to $+7.0$. On MeasureBench, \ours is best on all four reading types. The three score-driven searches fall below the unselected ReAct on dial, digital, and linear readings and gain only on the small composite type.

\begin{table}[!htbp]
\caption{Test accuracy (\%) per TIR-Bench task family, DeepSeek. ReAct is the mean of two test runs, ReAct-12 is one run, and each searched method is the mean of its three selected agents. Bold marks the best value in each row.}
\label{tab:family}
\centering
\small
\begin{tabular}{lrcccccc}
\toprule
Family & $n$ & ReAct & ReAct-12 & ADAS-MM & Top-$k$ & KDLoop-lite & \ours \\
\midrule
color            & 81 & 69.1 & 70.4 & 72.4 & 71.2 & 70.0 & \textbf{77.4} \\
contrast         & 35 & \textbf{62.9} & 60.0 & 61.9 & 60.0 & 61.0 & 59.0 \\
instrument       & 64 & 27.3 & 34.4 & 32.8 & 19.8 & 29.2 & \textbf{40.1} \\
math             & 99 & 74.7 & 77.8 & 77.1 & 77.1 & 76.8 & \textbf{84.2} \\
maze             & 99 & 76.3 & 86.9 & 85.2 & 86.5 & 77.8 & \textbf{95.3} \\
OCR              & 46 & 46.7 & 50.0 & 49.3 & 47.1 & 49.3 & \textbf{58.7} \\
RefCOCO          & 99 & 57.6 & 54.5 & 60.6 & 56.9 & 55.2 & \textbf{66.7} \\
rotation         & 60 & 84.2 & \textbf{93.3} & 90.0 & 89.4 & 90.0 & 91.1 \\
spot difference  & 81 & 48.6 & 59.9 & 55.4 & 51.8 & 51.7 & \textbf{70.4} \\
symbolic         & 36 & 83.3 & 86.1 & \textbf{87.0} & 85.2 & 82.4 & 84.3 \\
visual search    & 100 & 73.0 & 70.0 & \textbf{78.0} & 76.3 & 73.0 & 76.7 \\
word search      & 83 & 89.2 & \textbf{97.6} & 90.8 & 92.0 & 90.8 & 96.8 \\
\midrule
all              & 883 & 66.9 & 70.9 & 71.1 & 69.1 & 68.0 & \textbf{76.9} \\
\bottomrule
\end{tabular}
\end{table}

\begin{table}[!htbp]
\caption{Test accuracy (\%) per MeasureBench reading type, DeepSeek, with the same conventions as \cref{tab:family}.}
\label{tab:reading}
\centering
\small
\begin{tabular}{lrcccccc}
\toprule
Reading type & $n$ & ReAct & ReAct-12 & ADAS-MM & Top-$k$ & KDLoop-lite & \ours \\
\midrule
composite & 56 & 7.1 & 7.1 & 14.3 & 9.5 & 11.9 & \textbf{20.2} \\
dial      & 664 & 50.1 & 52.0 & 47.6 & 48.0 & 47.8 & \textbf{55.6} \\
digital   & 48 & 63.5 & 64.6 & 61.8 & 61.1 & 61.1 & \textbf{68.8} \\
linear    & 312 & 30.6 & 34.3 & 27.9 & 28.5 & 29.9 & \textbf{37.8} \\
\midrule
all       & 1080 & 42.8 & 45.1 & 40.8 & 41.0 & 41.4 & \textbf{49.2} \\
\bottomrule
\end{tabular}
\end{table}

\section{Results per Seed}
\label{app:seeds}

\cref{tab:seeds} lists the test accuracy of every selected agent. On TIR-Bench with DeepSeek, the worst seed of \ours (76.4) is 3.2 points above the best seed of any baseline search. On MeasureBench, every seed of \ours beats every baseline seed. With Qwen, the seeds of \ours spread more (71.7 to 77.6 on TIR-Bench), and each still beats every ADAS-MM seed.

\begin{table}[!htbp]
\caption{Test accuracy (\%) of the agent selected by each seed (s0, s1, s2). Top-$k$ and KDLoop-lite ran with DeepSeek only.}
\label{tab:seeds}
\centering
\small
\setlength{\tabcolsep}{4pt}
\begin{tabular}{l ccc ccc ccc ccc}
\toprule
 & \multicolumn{6}{c}{DeepSeek-V4.1-Flash} & \multicolumn{6}{c}{Qwen3.8-Flash} \\
\cmidrule(lr){2-7}\cmidrule(lr){8-13}
 & \multicolumn{3}{c}{TIR-Bench} & \multicolumn{3}{c}{MeasureBench} & \multicolumn{3}{c}{TIR-Bench} & \multicolumn{3}{c}{MeasureBench} \\
\cmidrule(lr){2-4}\cmidrule(lr){5-7}\cmidrule(lr){8-10}\cmidrule(lr){11-13}
Method & s0 & s1 & s2 & s0 & s1 & s2 & s0 & s1 & s2 & s0 & s1 & s2 \\
\midrule
ADAS-MM     & 70.0 & 73.2 & 70.3 & 42.5 & 38.8 & 41.1 & 63.9 & 65.4 & 66.9 & 37.5 & 42.9 & 38.1 \\
Top-$k$     & 68.3 & 70.1 & 69.0 & 41.4 & 41.0 & 40.6 & -- & -- & -- & -- & -- & -- \\
KDLoop-lite & 65.9 & 68.2 & 70.1 & 39.9 & 43.1 & 41.0 & -- & -- & -- & -- & -- & -- \\
\ours       & \textbf{76.4} & \textbf{76.9} & \textbf{77.3} & \textbf{46.8} & \textbf{48.6} & \textbf{52.3} & \textbf{77.6} & \textbf{75.3} & \textbf{71.7} & \textbf{45.6} & \textbf{49.9} & \textbf{45.0} \\
\midrule
ReAct (unselected) & \multicolumn{3}{c}{66.9} & \multicolumn{3}{c}{42.8} & \multicolumn{3}{c}{69.0} & \multicolumn{3}{c}{42.0} \\
\bottomrule
\end{tabular}
\end{table}

\section{Evaluation Noise}
\label{app:noise}

\begin{figure}[!htbp]
\centering
\includegraphics[width=\textwidth]{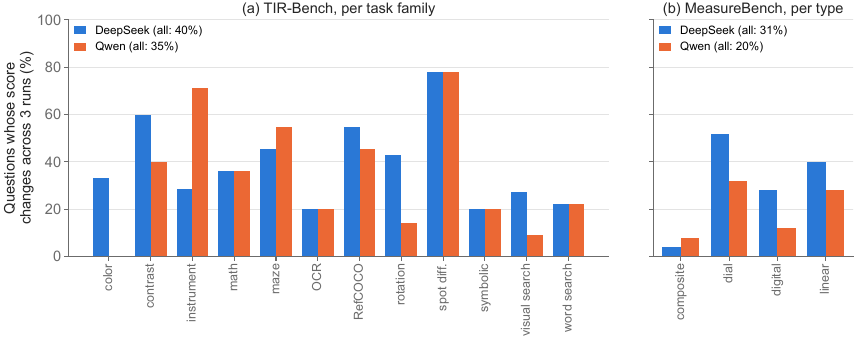}
\caption{(a, b)~Share of validation questions whose score changes across three runs of the initial ReAct agent, per task family or reading type. The legend gives the share over all 100 questions.}
\label{fig:noise}
\end{figure}

\cref{fig:noise}a--b shows how much one agent's validation score moves between runs. Across three runs of the initial ReAct, the score of 40\% of TIR-Bench questions changes with DeepSeek and 35\% with Qwen. On MeasureBench, the shares are 31\% and 20\%. Spot the difference changes most (78\% with both backbones). Re-evaluation rejected 7 of the 34 candidates that passed the gate once (\cref{fig:main}c), namely 0 of 7 on TIR-Bench with DeepSeek, 2 of 9 on MeasureBench with DeepSeek, 3 of 9 on TIR-Bench with Qwen, and 2 of 9 on MeasureBench with Qwen.

\section{Case Studies}
\label{app:cases}

\begin{figure}[!htbp]
\centering
\includegraphics[width=\textwidth]{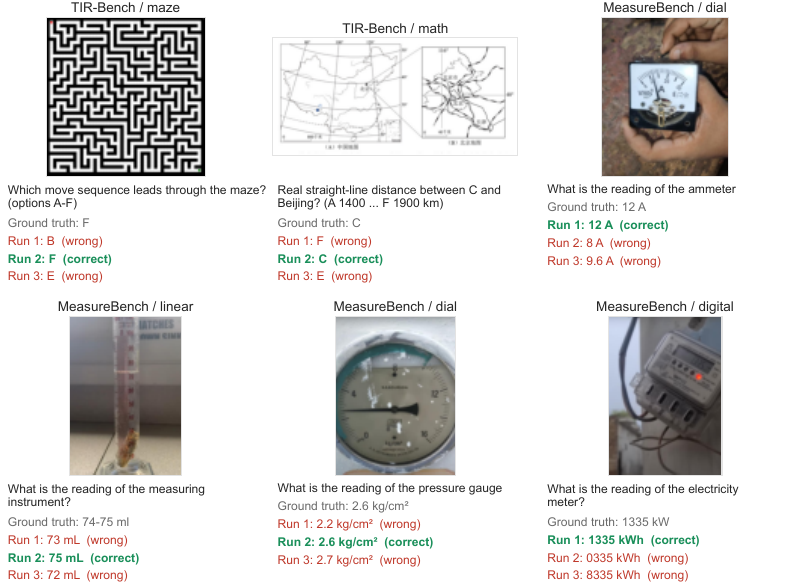}
\caption{Three runs of the same ReAct agent (DeepSeek) on six validation questions. Correct answers are shown in green and wrong answers in red. The ground truth is given as in the benchmark, and MeasureBench accepts an interval.}
\label{fig:cases}
\end{figure}

\cref{fig:cases} shows six validation questions on which three runs of the same DeepSeek ReAct agent give three different answers and only one is correct. In the maze case, all three runs use all six model calls that the step limit allows, the failure that the health check reports and that the first accepted repairs of \ours address. A search that scores agents once cannot tell such a question from one the agent has learned to solve.

\end{document}